%% file: main.tex
\documentclass[10pt,twocolumn,letterpaper]{article}

\usepackage{cvpr}              

\usepackage[table]{xcolor}
\usepackage{booktabs}

\definecolor{TMEgreen}{RGB}{23,114,69}
\definecolor{TMEgreenbg}{RGB}{229,243,234}
\definecolor{cvprblue}{rgb}{0.21,0.49,0.74}
\definecolor{hepurple}{HTML}{603F83}

\usepackage[pagebackref,breaklinks,colorlinks,allcolors=cvprblue]{hyperref}

\usepackage{booktabs,multirow,graphicx,xcolor}

\definecolor{TCGain}{HTML}{16834A}
\definecolor{TCLoss}{HTML}{C0392B}

\newcommand{\tcpos}[2]{\ensuremath{#1^{\textcolor{TCGain}{+#2}}}}
\newcommand{\tcneg}[2]{\ensuremath{#1^{\textcolor{TCLoss}{-#2}}}}
\newcommand{\tcbest}[2]{\ensuremath{\mathbf{#1}^{\textcolor{TCGain}{+#2}}}}
\newcommand{\tcsecond}[2]{\ensuremath{\underline{#1}^{\textcolor{TCGain}{+#2}}}}
\newcommand{\tcdpos}[1]{\textcolor{TCGain}{\ensuremath{+#1}}}
\newcommand{\tcdneg}[1]{\textcolor{TCLoss}{\ensuremath{-#1}}}

\definecolor{TMEnavy}{HTML}{253B56}
\definecolor{TMEblue}{HTML}{E8EFF7}
\definecolor{TMEstripe}{HTML}{F5F7FA}
\definecolor{TMEgreen}{HTML}{177245}
\definecolor{TMEgreenbg}{HTML}{E5F3EA}

\def\confName{CVPR}
\def\confYear{2027}

\title{\LARGE\bfseries
\raisebox{-0.10cm}{\includegraphics[height=1.2cm]{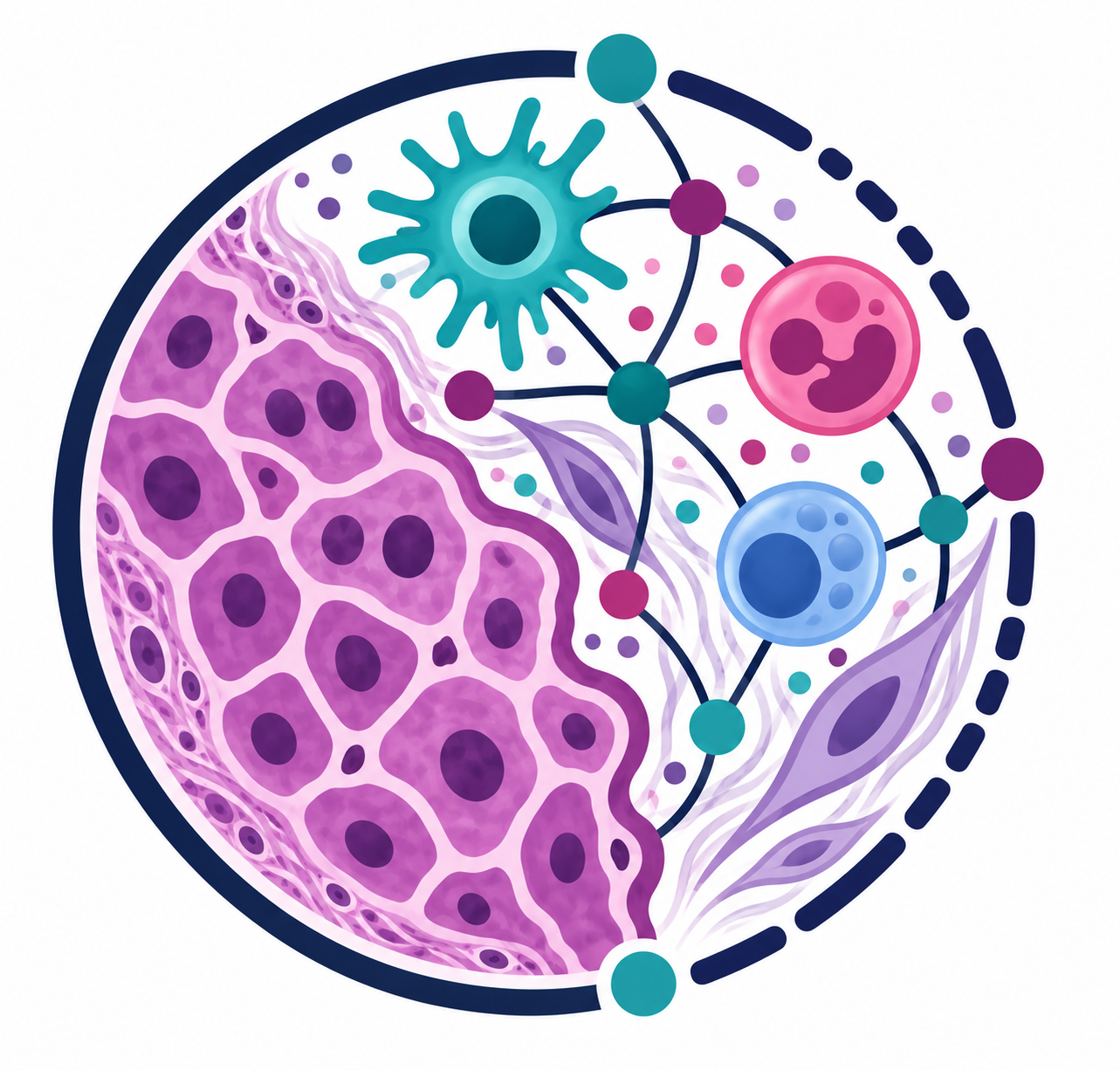}}\hspace{0.4em} \textcolor{hepurple}{TME}-Context: Biologically Grounded Tumor Microenvironment Conditioning for Few-Shot Whole-Slide Image Classification}

\author{Dibaloke Chanda \quad Praveen Madiraju\\
Department of Computer Science, Marquette University\\
{\tt\small \{dibaloke.chanda, praveen.madiraju\}@marquette.edu}
}

\begin{document}
\maketitle

\begin{abstract}
Cancer diagnosis and subtyping rely on interpreting tissue architecture, cellular morphology, and spatial organization in histopathology images. Automating this assessment is challenging because gigapixel slides contain heterogeneous tissue and expert-labeled training data are often limited. Under few-shot supervision, whole-slide image (WSI) models must therefore learn which visual evidence matters from a small number of labeled patients. Our insight is that quantitative descriptions of the tissue composition, cellular populations, and spatial organization observed in each slide can provide explicit, slide-specific context for prediction. In this work, we introduce \textbf{TME-Context}, a framework for incorporating quantitative tumor-microenvironment measurements into few-shot WSI classification. The framework comprises three main variants: \textbf{TC-LR}, which predicts directly from quantitative TME measurements; \textbf{TC-Fusion}, which combines TME-derived and native WSI model predictions; and \textbf{TC-Adapter}, which uses TME measurements to condition prototype or semantic-query representations within frozen visual models. We evaluate these variants across four TCGA cohorts, six architecture families, and two visual encoders using five patient-disjoint folds. In 16-shot experiments, TC-LR, TC-Fusion50, TC-FusionVal, and TC-Adapter outperform the native WSI baselines in 39/48, 47/48, 43/48, and 37/48 configurations, respectively. These findings highlight the predictive value of biological signals captured by quantitative TME measurements and their potential to complement learned WSI representations.

\end{abstract}
\section{Introduction}
\label{sec:intro}

Whole-slide image (WSI) classification requires learning diagnostically relevant patterns from gigapixel images using supervision available primarily at the slide level. Multiple-instance learning~\cite{gadermayr2024multiple,zhang2025patches,wang2024advances,yu2025exploring} (MIL) addresses this challenge by representing each slide as a bag of patch embeddings and learning an aggregation function for slide-level prediction. Vision–language~\cite{chanda2026new} approaches introduce pathology knowledge through textual descriptions~\cite{shi2024vila,nguyen2025mgpath}, prototype-guided aggregation~\cite{shi2024vila,guo2025focus} and cross-scale alignment~\cite{han2025mscpt}. More recent methods further adapt semantic guidance to individual slides~\cite{xu2026muse,li2026universal}. Together, these developments highlight the importance of \textbf{informative priors} for learning from limited WSI supervision.

These approaches motivate a complementary question: \textit{Can aggregation also benefit from an explicit description of the tissue and cellular organization observed in each individual slide?} Such guidance would connect the model’s semantic representations to measurable properties of the specimen.

Many of the visual properties described in pathology language can be expressed quantitatively. Tissue proportions summarize slide composition, cell densities characterize local populations and neighborhood measurements describe relationships between tumor, immune, and stromal cells. Together, these measurements provide a structured account of the tumor and its surrounding microenvironment~\cite{anderson2020tumor}. Resources such as OpenTME~\cite{galama2026opentme} make these H\&E-derived measurements available at cohort scale through automated tissue segmentation, cell classification, and spatial analysis.

This creates an opportunity to study whether a compact numerical description of the observed slide can guide a few-shot WSI model toward relevant visual evidence. Because these measurements are computed from the same histology image, their role is to expose structured information that may be difficult to learn from sparse slide-level description. Following this insight, we introduce \textbf{TME-Context}, a framework for incorporating quantitative tumor-microenvironment (TME) measurements into few-shot WSI classification. The following are some related works that motivate the need for such an approach.

\textbf{Tumor Microenvironment Profiling from Histopathology.}
Recent advances in computational pathology (CPath) have enabled quantitative characterization of the TME directly from H\&E stained WSIs. Early approaches, such as Lunit SCOPE~\cite{paeng2019pan,park2022artificial}, characterized spatial immune infiltration and identified inflamed, immune-excluded, and immune-desert phenotypes. Diao et al.~\cite{diao2021human} introduced 607 human-interpretable image features capturing cellular composition, tissue morphology, and spatial relationships. Moving beyond explicit cell and tissue measurements, HistoTME~\cite{patkar2024predicting} employed weakly supervised learning to predict cell-type-specific transcriptomic signatures from WSIs, while HistoTME-v2~\cite{patkar2025towards} extended this approach to pan-cancer TME profiling and spatial localization. 

More recently, Atlas H\&E-TME~\cite{standvoss2026atlas} enabled large-scale tissue, cellular, and spatial profiling, with OpenTME~\cite{galama2026opentme} providing precomputed quantitative TME representations for TCGA cohorts. While these approaches demonstrate the feasibility of extracting biologically meaningful TME information from routine histology, their primary emphasis is on microenvironment characterization or molecular phenotype prediction. 

In contrast, our work investigates how quantitative, slide-specific TME measurements can serve as complementary contextual information for few-shot WSI classification.

\textbf{Biologically Informed Representations for Computational Pathology.} Recent studies have demonstrated the value of incorporating biologically meaningful information into CPath models. SPoTLIghT~\cite{lapuente2024integrating} integrates histopathology and transcriptomic data to infer spatial cellular distributions and derive 96 interpretable features characterizing TME organization, demonstrating their utility for prognostic prediction.

Similarly, COMPASS~\cite{shen2026generalizable} introduces a concept-bottleneck foundation model that represents tumor--immune interactions through 44 biologically grounded concepts derived from transcriptomic profiles, enabling interpretable immunotherapy response prediction across cancer types. 

Moving toward multimodal WSI classification, TEMI~\cite{wang2026transcriptomic} leverages transcriptomic supervision to align histopathological and molecular representations, improving molecular subtype identification. 

Collectively, these studies highlight the potential of biologically informed representations to enhance predictive modeling beyond morphology alone. Building on this direction, we investigate whether quantitative, slide-specific TME characteristics, including tissue composition, cellular populations, and spatial organization, can provide complementary context for few-shot WSI classification. Unlike approaches relying on transcriptomic supervision or learned linguistic concepts, our framework uses measured TME features derived directly derived from H\&E WSIs. This approach has the advantage of not relying on molecular data availability, which is costly to obtain.

In summary, the following are our contributions: 

\begin{itemize}
    
\item \textbf{Quantitative TME as slide-specific biological context.}
We introduce \textit{TME-Context}, a framework that leverages quantitative measurements of tissue composition, cellular populations, and spatial organization for few-shot whole-slide classification through standalone TME-based prediction, probability-level fusion with native WSI models, and gated conditioning of native visual or semantic representations.

    \item \textbf{A comprehensive evaluation across architectures and cohorts.}
    We evaluate four TCGA cohorts, six WSI architecture families, and two visual encoders using five patient-disjoint folds. This research examines the value of quantitative TME context across different cancer subtyping tasks, model architectures, and visual representations.

    \item \textbf{Improved classification under limited supervision.}
    We demonstrate that incorporating slide-specific TME context improves classification across most evaluated settings, with particularly strong gains in breast cancer subtyping, highlighting the value of quantitative tissue organization when labeled training data are scarce.
\end{itemize}

\section{Methodology}

In this section, we first describe the WSI representations
and quantitative TME measurements used in our framework.
We then introduce three TME-Context variants: TC-LR,
TC-Fusion, and TC-Adapter, followed by the biological
tokenization and query-conditioning mechanisms underlying
TC-Adapter. We further outline the native WSI architectures
and conclude with the training objectives and matched
controls used to evaluate the contribution of
slide-specific biological context.

\paragraph{Study Cohorts and TME Profiles.}
We consider four cancer cohorts from The Cancer Genome
Atlas (TCGA)~\cite{weinstein2013cancer}, each corresponding to a binary
histopathological classification task: lung cancer
(NSCLC), distinguishing lung adenocarcinoma (LUAD)
from lung squamous cell carcinoma (LUSC); breast
cancer (BRCA), distinguishing invasive ductal carcinoma
(IDC) from invasive lobular carcinoma (ILC);
colorectal cancer (CRC), distinguishing adenocarcinoma
not otherwise specified (NOS) from mucinous
adenocarcinoma; and bladder cancer (BLCA),
distinguishing non-papillary from papillary carcinoma.

To characterize the tumor microenvironment, we leverage
OpenTME~\cite{galama2026opentme}, a publicly accessible research dataset of
precomputed quantitative TME profiles derived from
TCGA WSIs. These profiles are generated
using Atlas H\&E-TME~\cite{standvoss2026atlas}, a computational pathology
application built on the Atlas pathology foundation
model~\cite{alber2025atlas}. The underlying analysis pipeline performs
tissue segmentation, cell detection and classification,
and spatial neighborhood analysis, providing
slide-level measurements of tissue morphology,
cellular composition, and spatial organization.
We use these measurements as complementary
biological information alongside the visual
representations extracted from each WSI.

\paragraph{Whole-Slide Image Representation.}\label{sec:1}
Given an WSI
$\mathcal{I}_i$, we extract tissue-containing patches
at a set of magnifications $\mathcal{S}$. At each magnification
$s \in \mathcal{S}$, the slide is represented by
$N_i^{(s)}$ patches, denoted as
$\mathcal{P}_i^{(s)} =
\{P_{i,n}^{(s)}\}_{n=1}^{N_i^{(s)}}$.
We encode each patch using a pretrained visual encoder
$f_{\theta}$ to obtain its feature representation:
\begin{equation}
\mathbf{x}_{i,n}^{(s)}
= f_{\theta}(P_{i,n}^{(s)})
\in \mathbb{R}^{D_s}
\end{equation}
where $\theta$ denotes the encoder parameters and
$D_s$ is the resulting feature dimension.
The patch embeddings at magnification $s$ form
a feature bag
$X_i^{(s)} =
\{\mathbf{x}_{i,n}^{(s)}\}_{n=1}^{N_i^{(s)}}$.
We denote the complete WSI representation as
$\mathcal{X}_i = \{X_i^{(s)}\}_{s \in \mathcal{S}}$,
which serves as input to the downstream WSI model.
\paragraph{Quantitative TME Representation.}
TME measurements
capture tissue architecture, cellular composition,
and spatial interactions, including tertiary lymphoid
structure (TLS) characteristics where available.
We employ a common panel of 62 features for NSCLC,
CRC, and BLCA, and a morphology-focused panel of
64 features for BRCA. For slide $i$, we denote the
TME measurements as $\mathbf{t}_i \in \mathbb{R}^{d}$,
where $d \in \{62,64\}$ is the number of features. These subsets were selected with assistance from GPT-6 Astra, prompted to identify biologically relevant measurements from over $4,500$ quantitative readouts provided by OpenTME.

We apply feature-specific transformations, including
unit conversions and logarithmic scaling where
appropriate. Missing values are replaced with
training-set medians, and the resulting measurements
are standardized as follows:
\begin{equation}
z_{ij} =
\frac{\widehat{t}_{ij}-\mu_j}{\sigma_j}
\end{equation}
where $\widehat{t}_{ij}$ is the transformed and
imputed value of feature $j$ for slide $i$, and
$\mu_j$ and $\sigma_j$ denote its training-set mean
and standard deviation, respectively.
The resulting feature vector
$\mathbf{z}_i \in \mathbb{R}^{d}$ provides the
normalized TME representation. All preprocessing
statistics are estimated from the training set
and applied unchanged during validation and testing.

\paragraph{TME-Context Variants.}
We investigate three approaches for incorporating
quantitative TME information into WSI classification.
\textbf{TC-LR} employs an L2-regularized logistic
regression classifier trained exclusively on the
standardized TME feature vector $\mathbf{z}_i$.
\textbf{TC-Fusion} combines the predictions of
TC-LR with those of a native WSI classifier.
Let $\mathbf{p}_i^{\mathrm{Native}}$ and
$\mathbf{p}_i^{\mathrm{LR}}$ denote their respective
class probability vectors for slide $i$.
The fused prediction is obtained as:
\begin{equation}
\mathbf{p}_i^{\mathrm{Fusion}}
=
(1-\alpha)\mathbf{p}_i^{\mathrm{Native}}
+\alpha\mathbf{p}_i^{\mathrm{LR}}
\end{equation}
where $\alpha \in [0,1]$ controls the contribution
of TME-based predictions. We consider two variants:
\textbf{TC-Fusion50}, which assigns equal weights
($\alpha=0.5$), and \textbf{TC-FusionVal}, which
selects $\alpha$ using held-out validation patients.

Unlike these approaches, which rely on TME-only
classification or prediction-level fusion,
\textbf{TC-Adapter} incorporates biological context
directly into the native WSI model. Specifically,
it transforms the standardized TME measurements
into biologically grouped phenotype tokens and
uses them to condition intermediate visual or
semantic representations through a trainable
cross-attention module. The native model remains
frozen, allowing TC-Adapter to learn slide-specific
biological conditioning without modifying its
original parameters.
\begin{figure*}[t]
    \centering
    \includegraphics[width=\linewidth]{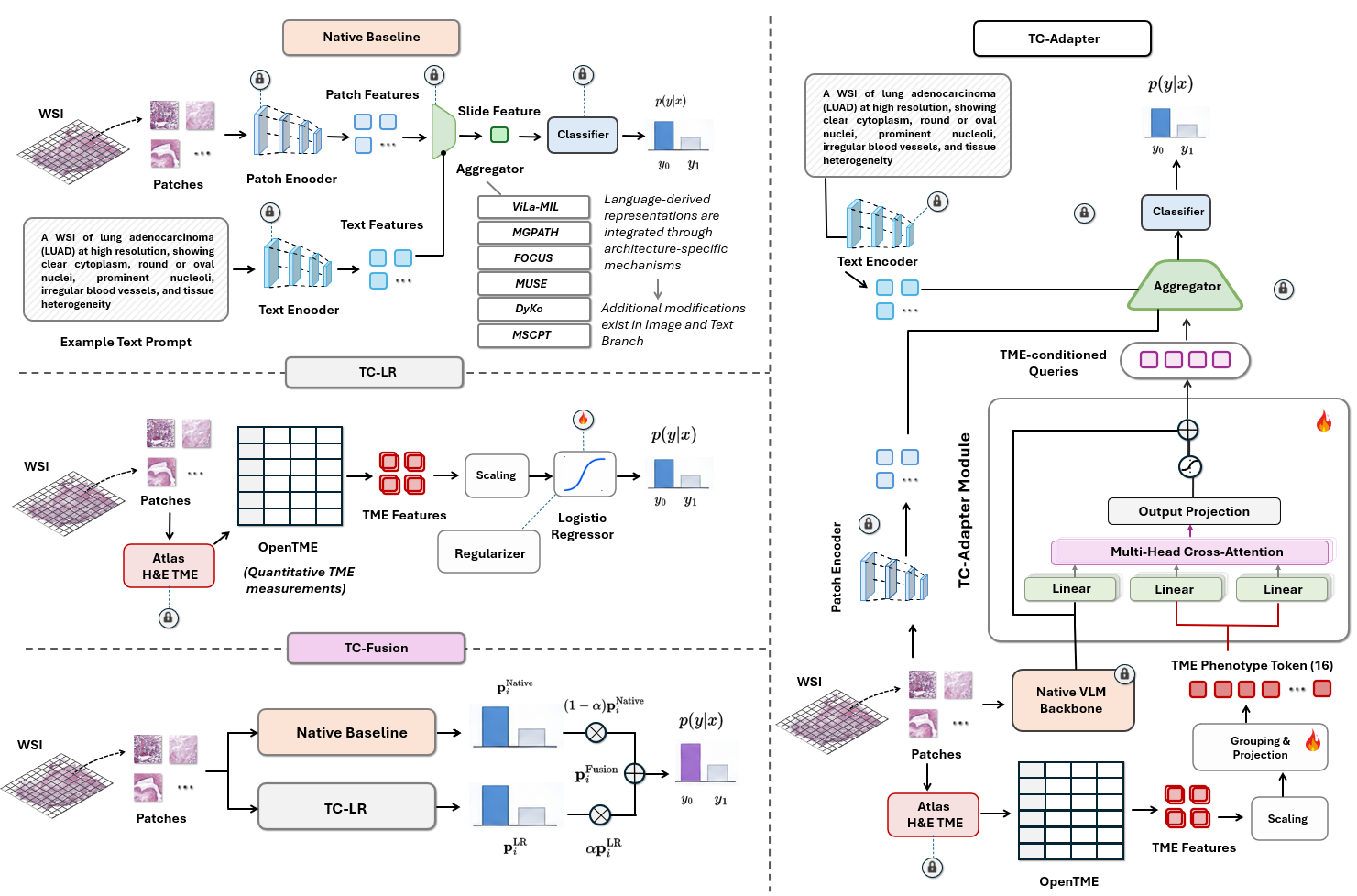}
    
\caption{\textbf{Overview of the TME-Context framework.}
\textbf{(A) Native Baseline:} Original vision-language WSI models integrate visual and language-derived representations through architecture-specific mechanisms.
\textbf{(B) TC-LR:} Quantitative tumor microenvironment (TME) measurements from OpenTME are standardized and used to train an L2-regularized logistic regression classifier.
\textbf{(C) TC-Fusion:} Native WSI and TC-LR class probabilities are combined through fixed-weight (TC-Fusion50) or validation-selected (TC-FusionVal) averaging.
\textbf{(D) TC-Adapter:} Quantitative TME measurements are transformed into biologically grouped phenotype tokens that condition native visual or semantic queries through trainable cross-attention and gated residual adaptation. The conditioned representations are processed by the frozen architecture-specific model to produce slide-level predictions.}
\label{fig:tme_context_framework}

    \label{fig:arch}
\end{figure*}

\paragraph{Native WSI Architectures.}
We consider six WSI classification architectures
representing different approaches to visual aggregation
and vision-language learning.
\textit{ViLa-MIL}~\cite{shi2024vila} uses multiscale visual representations
and language-guided prototypes for slide-level
classification, while \textit{MGPATH}~\cite{nguyen2025mgpath} combines
prototype-based representations with graph-based
aggregation.
\textit{FOCUS}~\cite{guo2025focus} employs semantic queries to identify
informative patches and aggregate visual evidence,
whereas \textit{MUSE}~\cite{xu2026muse} uses class-level semantic
representations for sparse expert routing.
\textit{DyKo}~\cite{li2026universal} incorporates retrieved conceptual
knowledge into visual and semantic attention,
while \textit{MSCPT}~\cite{han2025mscpt} combines multiscale visual
information with text-graph representations.

Where applicable, pathology descriptions are encoded
using the text encoder associated with the selected
vision-language backbone (PLIP or CLIP-RN50):
\begin{equation}
\mathbf{H}_{\mathrm{text}}
= E_{\mathrm{text}}^{(b)}(\mathcal{P}_{\mathrm{text}}),
\quad b \in \{\mathrm{PLIP}, \mathrm{CLIP\mbox{-}RN50}\}
\end{equation}
where $\mathcal{P}_{\mathrm{text}}$ denotes the pathology
descriptions and $\mathbf{H}_{\mathrm{text}}$ represents
the resulting semantic embeddings. These embeddings
are incorporated through architecture-specific
mechanisms. Some architectures, such as \textit{DyKo}, additionally employ extensive architecture-specific prompt and concept knowledge banks, which are abstracted from the general formulation for clarity. Further details on these representations and their construction are provided in the Supplementary Material.

Together, these architectures provide diverse
aggregation mechanisms for investigating the
effectiveness of TME-based conditioning.
Across all architectures, the original model
parameters, including native text encoders,
remain frozen, and only the TME-conditioning
module is trained.
This preserves each model's native computation while
allowing slide-specific biological context to
influence its aggregation process.

\paragraph{Biologically Grouped Phenotype Tokens.}
For TC-Adapter, we organize the standardized TME
feature vector $\mathbf{z}_i$ into $G=16$
predefined biological groups, capturing distinct
aspects of tissue architecture, cellular composition,
and spatial interactions. Let $\mathcal{G}_g$
denote the set of feature indices associated with
the $g$-th group. We encode the corresponding
measurements $\mathbf{z}_{i,\mathcal{G}_g}$
into an $h$-dimensional phenotype token using
a two-layer multilayer perceptron (MLP):
\begin{equation}
\mathbf{h}_{ig}
=
\operatorname{LN}\left(
f_{\tau(g)}(\mathbf{z}_{i,\mathcal{G}_g})
+\mathbf{e}_g
\right)
\end{equation}
where $f_{\tau(g)}$ denotes the MLP assigned to
group $g$, $\mathbf{e}_g \in \mathbb{R}^{h}$
is a learnable group embedding, and
$\operatorname{LN}$ represents layer normalization.
We employ separate MLPs for tissue-related groups,
while cellular and spatial groups share encoders
within their respective families.
The resulting tokens are stacked to form
$H_i = [\mathbf{h}_{i1},\ldots,\mathbf{h}_{iG}]^\top
\in \mathbb{R}^{G \times h}$.

For the 62-feature panel, we construct five
tissue/TLS tokens and eleven cellular/spatial
tokens, while the 64-feature BRCA panel uses
six tissue-related and ten cellular/spatial
tokens. These phenotype tokens provide
slide-specific biological context for the
subsequent query-conditioning mechanism. Further implementation details are provided
in the Supplementary Material.

\paragraph{Phenotype-Guided Query Conditioning.}
TC-Adapter incorporates slide-specific biological context
by conditioning the native model's prototype or semantic
queries through gated cross-attention. Let
$Q_i^{(s)} \in \mathbb{R}^{K_s \times D}$
denote the native queries for slide $i$ at conditioning
branch $s$, where $K_s$ is the number of queries and
$D$ is their feature dimension. We project these queries
into the $h$-dimensional phenotype space and use
multi-head attention to retrieve relevant biological
information:
\begin{equation}
A_i^{(s)} =
\operatorname{MHA}\left(
Q_i^{(s)}W_P,
\overline{H}_i^{(s)},
\overline{H}_i^{(s)}
\right)
\end{equation}
where $W_P \in \mathbb{R}^{D \times h}$
is a learnable projection and
$\overline{H}_i^{(s)}$ denotes the phenotype tokens
used by branch $s$. For multiscale prototype
conditioning, we use the corresponding tissue-related
or cellular/spatial tokens with learnable scale
embeddings, while semantic-query conditioning
uses all sixteen tokens.

We then project the attended features
$A_i^{(s)} \in \mathbb{R}^{K_s \times h}$
back into the native feature space and update
the queries through a gated residual connection:
\begin{equation}
\widetilde{Q}_i^{(s)}
=
Q_i^{(s)}
+
\sigma(a_s) A_i^{(s)}W_R
\end{equation}
where $W_R \in \mathbb{R}^{h \times D}$
is a learnable output projection and
$\sigma(a_s)$ is a sigmoid-gated scalar controlling
the contribution of biological context.
We initialize $\sigma(a_s)=0.1$ and use
$h=128$, four attention heads, and dropout
of $0.1$. Multiscale prototype conditioning
employs separate gates for each branch, whereas
semantic-query conditioning uses a shared gate.
The conditioned queries $\widetilde{Q}_i^{(s)}$
are passed to the native aggregation mechanism,
whose parameters remain frozen.

\paragraph{Training and Optimization.}
We train the TME-Context variants under a common
few-shot learning protocol. Let
$\mathcal{D}_{\mathrm{train}} =
\{(\mathcal{X}_i,\mathbf{z}_i,y_i)\}_{i=1}^{N}$
denote the training set of $N$ WSIs, where $y_i$
is the ground-truth class label. Missing TME
measurements are imputed using training-fold
medians, followed by standardization using
training-fold statistics.

For \textit{TC-LR}, we optimize a linear classifier
with weights $W$ and bias $\mathbf{b}$ using
L2-regularized cross-entropy:
\begin{equation}
\mathcal{L}_{\mathrm{LR}}
=
-\frac{1}{N}\sum_{i=1}^{N}
\log p_i^{\mathrm{LR}}(y_i)
+\lambda\|W\|_F^2
\end{equation}
where $\mathbf{p}_i^{\mathrm{LR}} =
\operatorname{softmax}(W\mathbf{z}_i+\mathbf{b})$
and $\lambda$ controls the regularization strength.
The regularization parameter is selected using
validation data. For \textit{TC-Fusion}, no
additional model parameters are learned; the fusion
weight $\alpha$ is either fixed at $0.5$ or selected
from $\{0,0.25,0.5,0.75,1\}$ using validation data.

For \textit{TC-Adapter}, we use pre-extracted
patch features from frozen visual encoders and
retain the trained native WSI model
$F_{\theta_0}$ without updating its parameters.
Only the conditioning parameters $\phi_c$ are
optimized. The conditioned predictions
$\mathbf{p}_i^{\mathrm{Adapter}} =
F_{\theta_0,\phi_c}(\mathcal{X}_i,\mathbf{z}_i)$
are trained using cross-entropy:
\begin{equation}
\mathcal{L}_{\mathrm{Adapter}}
=
-\frac{1}{N}\sum_{i=1}^{N}
\log p_i^{\mathrm{Adapter}}(y_i)
\end{equation}
We optimize the phenotype encoders and embeddings,
cross-attention projections, and residual gates
using Adam with a learning rate of $10^{-4}$
and weight decay of $10^{-5}$.

All variants are evaluated under matched
patient-disjoint folds. Validation data are used
for regularization and fusion-weight selection,
as well as architecture-specific checkpoint
selection and early stopping. Further implementation
details are provided in the Supplementary Material.

\paragraph{Matched Controls.}
To assess whether improvements arise from slide-specific
biological context rather than additional model capacity,
we compare TC-Adapter against three matched controls.
The \textit{Native} baseline uses the original WSI model
without TME conditioning. For the remaining conditions,
we vary the biological input while preserving the
conditioning architecture. Given the standardized TME
vector $\mathbf{z}_i$ of slide $i$, we define:
\begin{equation}
\widetilde{\mathbf{z}}_i^{(c)} =
\begin{cases}
\mathbf{0}, & c=\text{TC-Zero},\\
\mathbf{z}_{\pi(i)}, & c=\text{TC-Shuffled},\\
\mathbf{z}_i, & c=\text{TC-Adapter},
\end{cases}
\end{equation}
where $c$ denotes the experimental condition and
$\pi$ is a partition-specific permutation that
assigns each slide a complete TME feature vector
from a different patient within the same data
partition. \textit{TC-Zero} controls for additional
trainable capacity, while \textit{TC-Shuffled}
preserves the distribution of TME measurements
but disrupts their correspondence with the WSI.
In contrast, \textit{TC-Adapter} uses the slide's
actual biological measurements.

For each condition, we independently optimize the
conditioning parameters $\phi_c$ while keeping the
native model $F_{\theta_0}$ frozen.
All adapter conditions use identical architectures,
initial parameter values, and training protocols,
allowing us to assess the contribution of correctly
matched biological context.

\begin{table*}[!t]
\centering
\caption{Patient-level AUROC (\%) under 16 shots per class, averaged over five patient-disjoint folds. Colored superscripts show percentage-point change relative to the corresponding native WSI model (green: gain; red: loss). \textbf{Bold} and \underline{underlined} values mark the highest and second-highest means within each architecture--encoder row, including controls. Cohort-specific TC-LR AUROCs are 78.70 (NSCLC), 83.41 (BRCA), 62.31 (CRC), and 65.49 (BLCA). $\Delta_{\mathrm{LR}}$ is the best of Fusion50, FusionVal, and Adapter minus TC-LR. Zero and Shuffled are adapter ablations.}
\label{tab:tme_context_all}
\begingroup
\scriptsize
\setlength{\tabcolsep}{2.8pt}
\renewcommand{\arraystretch}{0.86}
\resizebox{0.8\textwidth}{!}{%
\begin{tabular}{lllccccccc}
\toprule
\textbf{Cohort} & \textbf{Architecture} & \textbf{Encoder} & \textbf{Native} & \textbf{Fusion50} & \textbf{FusionVal} & \textbf{Adapter} & \textbf{Zero} & \textbf{Shuffled} & $\Delta_{\mathrm{LR}}$ \\
\midrule
\multirow{12}{*}{\rotatebox[origin=c]{90}{\textbf{NSCLC}}} & \multirow{2}{*}{\textit{ViLa-MIL}} & PLIP & 84.99 & \tcbest{86.86}{1.87} & \tcsecond{85.86}{0.87} & \tcpos{85.07}{0.08} & \tcneg{84.76}{0.23} & \tcneg{84.98}{0.01} & \tcdpos{8.16} \\
 &  & RN50 & 69.27 & \tcsecond{78.34}{9.07} & \tcbest{79.53}{10.26} & \tcpos{76.69}{7.42} & \tcneg{69.20}{0.07} & \tcneg{65.18}{4.09} & \tcdpos{0.83} \\
\addlinespace[1pt]
 & \multirow{2}{*}{\textit{MGPATH}} & PLIP & 77.26 & \tcbest{82.29}{5.03} & \tcsecond{81.93}{4.67} & \tcpos{80.08}{2.82} & \tcpos{77.54}{0.28} & \tcneg{75.61}{1.65} & \tcdpos{3.59} \\
 &  & RN50 & 67.93 & \tcbest{80.85}{12.92} & \tcsecond{80.50}{12.57} & \tcpos{78.23}{10.30} & \tcpos{68.98}{1.05} & \tcneg{57.56}{10.37} & \tcdpos{2.15} \\
\addlinespace[1pt]
 & \multirow{2}{*}{\textit{FOCUS}} & PLIP & 75.30 & \tcsecond{80.99}{5.69} & \tcbest{81.61}{6.31} & \tcpos{75.90}{0.60} & \tcneg{74.34}{0.96} & \tcneg{74.04}{1.26} & \tcdpos{2.91} \\
 &  & RN50 & 64.33 & \tcsecond{75.09}{10.76} & \tcbest{78.56}{14.23} & \tcneg{63.38}{0.95} & \tcpos{65.08}{0.75} & \tcneg{62.78}{1.55} & \tcdneg{0.14} \\
\addlinespace[1pt]
 & \multirow{2}{*}{\textit{MUSE}} & PLIP & 75.92 & \tcbest{82.60}{6.68} & \tcsecond{82.50}{6.58} & \tcpos{79.81}{3.89} & \tcpos{76.74}{0.82} & \tcneg{71.81}{4.11} & \tcdpos{3.90} \\
 &  & RN50 & 53.45 & \tcsecond{70.02}{16.57} & \tcbest{76.54}{23.09} & \tcpos{64.91}{11.46} & \tcpos{53.49}{0.04} & \tcneg{52.36}{1.09} & \tcdneg{2.16} \\
\addlinespace[1pt]
 & \multirow{2}{*}{\textit{DyKo}} & PLIP & 68.95 & \tcsecond{79.86}{10.91} & \tcbest{80.17}{11.22} & \tcpos{73.45}{4.50} & \tcneg{68.89}{0.06} & \tcpos{69.21}{0.26} & \tcdpos{1.47} \\
 &  & RN50 & 65.61 & \tcbest{78.26}{12.65} & \tcsecond{77.21}{11.60} & \tcpos{69.99}{4.38} & \tcneg{65.54}{0.07} & \tcneg{63.77}{1.84} & \tcdneg{0.44} \\
\addlinespace[1pt]
 & \multirow{2}{*}{\textit{MSCPT}} & PLIP & 84.52 & \tcbest{87.12}{2.60} & \tcsecond{85.84}{1.32} & \tcpos{85.47}{0.95} & \tcpos{85.11}{0.59} & \tcpos{84.54}{0.02} & \tcdpos{8.42} \\
 &  & RN50 & 63.43 & \tcpos{75.82}{12.39} & \tcbest{79.97}{16.54} & \tcsecond{78.08}{14.65} & \tcpos{64.62}{1.19} & \tcneg{62.56}{0.87} & \tcdpos{1.27} \\
\midrule
\multirow{12}{*}{\rotatebox[origin=c]{90}{\textbf{BRCA}}} & \multirow{2}{*}{\textit{ViLa-MIL}} & PLIP & 75.12 & \tcpos{80.00}{4.88} & \tcbest{82.90}{7.78} & \tcsecond{81.28}{6.16} & \tcneg{74.94}{0.18} & \tcpos{75.71}{0.59} & \tcdneg{0.51} \\
 &  & RN50 & 65.71 & \tcpos{74.99}{9.28} & \tcbest{83.28}{17.57} & \tcsecond{78.05}{12.34} & \tcpos{65.78}{0.07} & \tcneg{61.93}{3.78} & \tcdneg{0.13} \\
\addlinespace[1pt]
 & \multirow{2}{*}{\textit{MGPATH}} & PLIP & 71.55 & \tcpos{78.47}{6.92} & \tcbest{83.52}{11.97} & \tcsecond{80.42}{8.87} & \tcpos{72.65}{1.10} & \tcneg{70.30}{1.25} & \tcdpos{0.11} \\
 &  & RN50 & 58.48 & \tcpos{73.63}{15.15} & \tcbest{83.12}{24.64} & \tcsecond{81.14}{22.66} & \tcneg{58.34}{0.14} & \tcneg{54.41}{4.07} & \tcdneg{0.29} \\
\addlinespace[1pt]
 & \multirow{2}{*}{\textit{FOCUS}} & PLIP & 66.64 & \tcsecond{76.53}{9.89} & \tcbest{81.29}{14.65} & \tcpos{69.90}{3.26} & \tcneg{66.32}{0.32} & \tcneg{65.60}{1.04} & \tcdneg{2.12} \\
 &  & RN50 & 60.25 & \tcsecond{71.93}{11.68} & \tcbest{83.16}{22.91} & \tcpos{61.90}{1.65} & \tcneg{60.06}{0.19} & \tcneg{58.36}{1.89} & \tcdneg{0.25} \\
\addlinespace[1pt]
 & \multirow{2}{*}{\textit{MUSE}} & PLIP & 54.67 & \tcsecond{77.25}{22.58} & \tcbest{79.76}{25.09} & \tcpos{65.62}{10.95} & \tcpos{55.56}{0.89} & \tcpos{54.87}{0.20} & \tcdneg{3.65} \\
 &  & RN50 & 56.29 & \tcsecond{76.74}{20.45} & \tcbest{80.31}{24.02} & \tcpos{74.20}{17.91} & \tcpos{57.98}{1.69} & \tcneg{54.36}{1.93} & \tcdneg{3.10} \\
\addlinespace[1pt]
 & \multirow{2}{*}{\textit{DyKo}} & PLIP & 65.65 & \tcsecond{76.93}{11.28} & \tcbest{81.41}{15.76} & \tcpos{69.32}{3.67} & \tcpos{66.27}{0.62} & \tcpos{66.25}{0.60} & \tcdneg{2.00} \\
 &  & RN50 & 63.10 & \tcsecond{78.88}{15.78} & \tcbest{83.43}{20.33} & \tcpos{68.49}{5.39} & 63.10 & 63.10 & \tcdpos{0.02} \\
\addlinespace[1pt]
 & \multirow{2}{*}{\textit{MSCPT}} & PLIP & 67.89 & \tcpos{75.75}{7.86} & \tcsecond{81.63}{13.74} & \tcbest{82.71}{14.82} & \tcneg{67.84}{0.05} & \tcneg{67.39}{0.50} & \tcdneg{0.70} \\
 &  & RN50 & 60.33 & \tcpos{73.92}{13.59} & \tcbest{83.41}{23.08} & \tcsecond{82.32}{21.99} & \tcpos{61.38}{1.05} & \tcneg{58.33}{2.00} & 0.00 \\
\midrule
\multirow{12}{*}{\rotatebox[origin=c]{90}{\textbf{CRC}}} & \multirow{2}{*}{\textit{ViLa-MIL}} & PLIP & 67.21 & \tcbest{68.37}{1.16} & \tcneg{66.42}{0.79} & \tcneg{66.62}{0.59} & \tcsecond{67.94}{0.73} & \tcpos{67.89}{0.68} & \tcdpos{6.06} \\
 &  & RN50 & 62.77 & \tcbest{65.68}{2.91} & \tcneg{62.07}{0.70} & \tcsecond{64.49}{1.72} & \tcneg{62.71}{0.06} & \tcpos{63.38}{0.61} & \tcdpos{3.37} \\
\addlinespace[1pt]
 & \multirow{2}{*}{\textit{MGPATH}} & PLIP & 69.66 & \tcsecond{70.11}{0.45} & \tcneg{69.04}{0.62} & \tcneg{65.58}{4.08} & \tcbest{70.25}{0.59} & \tcneg{63.79}{5.87} & \tcdpos{7.80} \\
 &  & RN50 & 60.23 & \tcbest{66.36}{6.13} & \tcsecond{61.33}{1.10} & \tcneg{60.01}{0.22} & \tcpos{60.27}{0.04} & \tcpos{61.29}{1.06} & \tcdpos{4.05} \\
\addlinespace[1pt]
 & \multirow{2}{*}{\textit{FOCUS}} & PLIP & 65.68 & \tcbest{67.30}{1.62} & \tcneg{65.61}{0.07} & \tcsecond{67.05}{1.37} & \tcneg{65.38}{0.30} & \tcneg{64.61}{1.07} & \tcdpos{4.99} \\
 &  & RN50 & 51.87 & \tcpos{56.96}{5.09} & \tcbest{58.25}{6.38} & \tcsecond{57.77}{5.90} & \tcpos{55.08}{3.21} & \tcpos{54.88}{3.01} & \tcdneg{4.06} \\
\addlinespace[1pt]
 & \multirow{2}{*}{\textit{MUSE}} & PLIP & 63.79 & \tcbest{67.93}{4.14} & \tcsecond{67.37}{3.58} & \tcneg{62.76}{1.03} & \tcneg{63.07}{0.72} & \tcpos{63.91}{0.12} & \tcdpos{5.62} \\
 &  & RN50 & 52.85 & \tcsecond{60.58}{7.73} & \tcbest{60.99}{8.14} & \tcneg{48.74}{4.11} & \tcneg{52.83}{0.02} & \tcpos{53.09}{0.24} & \tcdneg{1.32} \\
\addlinespace[1pt]
 & \multirow{2}{*}{\textit{DyKo}} & PLIP & 67.96 & \tcbest{68.41}{0.45} & \tcsecond{68.05}{0.09} & \tcneg{65.52}{2.44} & \tcneg{67.46}{0.50} & \tcneg{62.40}{5.56} & \tcdpos{6.10} \\
 &  & RN50 & 57.28 & \tcsecond{64.10}{6.82} & \tcbest{65.75}{8.47} & \tcpos{58.52}{1.24} & \tcneg{57.00}{0.28} & \tcneg{51.99}{5.29} & \tcdpos{3.44} \\
\addlinespace[1pt]
 & \multirow{2}{*}{\textit{MSCPT}} & PLIP & 71.58 & \tcneg{70.36}{1.22} & \tcneg{69.16}{2.42} & \tcneg{69.22}{2.36} & \tcsecond{72.62}{1.04} & \tcbest{72.65}{1.07} & \tcdpos{8.05} \\
 &  & RN50 & 61.96 & \tcbest{64.97}{3.01} & \tcpos{62.99}{1.03} & \tcsecond{63.49}{1.53} & \tcneg{61.81}{0.15} & \tcpos{62.84}{0.88} & \tcdpos{2.66} \\
\midrule
\multirow{12}{*}{\rotatebox[origin=c]{90}{\textbf{BLCA}}} & \multirow{2}{*}{\textit{ViLa-MIL}} & PLIP & 53.63 & \tcbest{57.73}{4.10} & \tcsecond{55.69}{2.06} & \tcpos{55.12}{1.49} & \tcneg{53.58}{0.05} & \tcpos{53.76}{0.13} & \tcdneg{7.76} \\
 &  & RN50 & 59.28 & \tcsecond{61.79}{2.51} & \tcbest{62.78}{3.50} & \tcpos{59.72}{0.44} & \tcneg{58.64}{0.64} & \tcneg{57.98}{1.30} & \tcdneg{2.71} \\
\addlinespace[1pt]
 & \multirow{2}{*}{\textit{MGPATH}} & PLIP & 52.74 & \tcbest{57.74}{5.00} & \tcsecond{57.61}{4.87} & \tcpos{56.33}{3.59} & \tcpos{53.04}{0.30} & \tcpos{53.61}{0.87} & \tcdneg{7.75} \\
 &  & RN50 & 50.40 & \tcpos{57.87}{7.47} & \tcbest{61.91}{11.51} & \tcsecond{58.26}{7.86} & \tcpos{50.42}{0.02} & \tcneg{45.55}{4.85} & \tcdneg{3.58} \\
\addlinespace[1pt]
 & \multirow{2}{*}{\textit{FOCUS}} & PLIP & 51.62 & \tcsecond{58.24}{6.62} & \tcbest{59.00}{7.38} & \tcneg{51.61}{0.01} & 51.62 & \tcneg{48.71}{2.91} & \tcdneg{6.49} \\
 &  & RN50 & 55.29 & \tcsecond{60.35}{5.06} & \tcbest{60.70}{5.41} & \tcneg{51.85}{3.44} & \tcneg{53.06}{2.23} & \tcneg{53.76}{1.53} & \tcdneg{4.79} \\
\addlinespace[1pt]
 & \multirow{2}{*}{\textit{MUSE}} & PLIP & 57.06 & \tcsecond{60.99}{3.93} & \tcbest{63.21}{6.15} & \tcpos{58.87}{1.81} & \tcpos{57.29}{0.23} & \tcpos{57.76}{0.70} & \tcdneg{2.28} \\
 &  & RN50 & 56.48 & \tcbest{62.70}{6.22} & \tcsecond{60.72}{4.24} & \tcpos{58.37}{1.89} & \tcpos{57.00}{0.52} & \tcneg{56.28}{0.20} & \tcdneg{2.79} \\
\addlinespace[1pt]
 & \multirow{2}{*}{\textit{DyKo}} & PLIP & 48.60 & \tcbest{59.38}{10.78} & \tcsecond{56.06}{7.46} & \tcpos{52.30}{3.70} & \tcpos{49.13}{0.53} & \tcpos{49.02}{0.42} & \tcdneg{6.11} \\
 &  & RN50 & 58.57 & \tcbest{61.26}{2.69} & \tcsecond{60.96}{2.39} & \tcpos{59.35}{0.78} & \tcpos{59.72}{1.15} & \tcpos{59.34}{0.77} & \tcdneg{4.23} \\
\addlinespace[1pt]
 & \multirow{2}{*}{\textit{MSCPT}} & PLIP & 55.82 & \tcbest{60.71}{4.89} & \tcsecond{60.60}{4.78} & \tcpos{58.72}{2.90} & \tcpos{57.61}{1.79} & \tcpos{56.68}{0.86} & \tcdneg{4.78} \\
 &  & RN50 & 62.58 & \tcbest{67.14}{4.56} & \tcsecond{63.13}{0.55} & \tcneg{62.09}{0.49} & \tcpos{62.62}{0.04} & \tcneg{59.00}{3.58} & \tcdpos{1.65} \\
\bottomrule
\end{tabular}%
}
\endgroup
\end{table*}

\section{Results}

\subsection{Overall Classification Performance}

We evaluate TME-Context across four TCGA cohorts
(NSCLC, BRCA, CRC, and BLCA) to assess the contribution
of quantitative biological information to few-shot
WSI classification. Table~\ref{tab:tme_context_all}
presents the results across six WSI architectures
and two visual encoders (PLIP~\cite{huang2023visual} and CLIP-RN50~\cite{radford2021learning}). Performance is reported as mean
patient-level AUROC across five patient-disjoint
folds, with 16 training examples per class.

\paragraph{Classification Performance.}
Incorporating quantitative TME information generally
improves classification over the native WSI models.
TC-Fusion50 achieves higher AUROC in 47 of 48
architecture--encoder--cohort configurations,
while TC-FusionVal and TC-Adapter improve upon
their native counterparts in 43 and 37
configurations, respectively.
The largest gain is observed on BRCA with MUSE
and PLIP, where TC-FusionVal improves AUROC
from 54.67\% to 79.76\% (+25.09 percentage
points). On NSCLC, TC-Fusion50 achieves the
highest AUROC of 87.12\% with MSCPT and PLIP.
These results demonstrate that quantitative
TME measurements can complement existing WSI
representations across diverse aggregation
architectures.

\paragraph{Interpretation and Insights.}
The benefit of combining visual and biological
information varies across cancer cohorts.
On NSCLC and CRC, the best TME-integrated
configuration exceeds the TME-only TC-LR baseline
in 9/12 and 10/12 comparisons, respectively.
In contrast, TC-LR remains highly competitive
on BRCA and BLCA, achieving AUROCs of 83.41\%
and 65.49\%, with integrated models surpassing
these references in only two and one configurations,
respectively. This suggests that the relative
contribution of visual representations and
quantitative TME measurements is task-dependent.

The matched controls further distinguish
improvements associated with biological context
from those attributable to additional trainable
capacity. TC-Adapter outperforms both TC-Zero
and TC-Shuffled in 36 of 48 configurations,
although these gains are not uniform across
cohorts. Notably, on CRC with MSCPT and PLIP,
the shuffled and zero-input controls outperform
the actual TME-conditioned adapter. Together,
these observations highlight the potential of
biological conditioning while emphasizing that
its effectiveness depends on the underlying
architecture and classification task.

\begin{table}[t]
\centering
\caption{\textbf{Summary of TME-Context performance.}
(A) Improvements over native WSI baselines at 16 shots.
(B) TC-Adapter versus Native and matched Zero/Shuffled controls.
(C) Robustness across few-shot settings.
Each shot setting includes 48 configurations across four
cohorts, six architectures, and two encoders.
$\Delta$AUROC denotes mean improvement in percentage points.}
\label{tab:tme_summary}

\begingroup
\footnotesize
\setlength{\tabcolsep}{6pt}
\renewcommand{\arraystretch}{1.18}

\begin{tabular}{@{}lcc@{}}
\toprule

\rowcolor{TMEblue}
\multicolumn{3}{l}{
\textcolor{TMEnavy}{\textbf{A. Overall Performance (16-shot)}}
} \\
\midrule
\textbf{Variant} &
\textbf{Wins / 48} &
\textbf{$\Delta$AUROC (pp)} \\
\midrule

\rowcolor{TMEstripe}
TC-LR        & 39/48 & +9.32 \\

TC-Fusion50  &
\cellcolor{TMEgreenbg}
\textcolor{TMEgreen}{\textbf{47/48}} &
+7.47 \\

\rowcolor{TMEstripe}
TC-FusionVal & 43/48 & +8.86 \\

TC-Adapter   & 37/48 & +4.32 \\

\addlinespace[4pt]
\midrule

\rowcolor{TMEblue}
\multicolumn{3}{l}{
\textcolor{TMEnavy}{\textbf{B. Biological Conditioning (16-shot)}}
} \\
\midrule
\textbf{Cohort} &
\textbf{vs. Native} &
\textbf{vs. Both Controls} \\
\midrule

\rowcolor{TMEstripe}
NSCLC & 11/12 & 11/12 \\

BRCA & 12/12 &
\cellcolor{TMEgreenbg}
\textcolor{TMEgreen}{\textbf{12/12}} \\

\rowcolor{TMEstripe}
CRC & 5/12 & 5/12 \\

BLCA & 9/12 & 8/12 \\

\midrule
\rowcolor{TMEstripe}
\textbf{Total} &
\textbf{37/48} &
\textcolor{TMEgreen}{\textbf{36/48}} \\

\addlinespace[4pt]
\midrule

\rowcolor{TMEblue}
\multicolumn{3}{l}{
\textcolor{TMEnavy}{\textbf{C. Few-Shot Robustness}}
} \\
\midrule
\textbf{Shots / Class} &
\textbf{Fusion50 Wins} &
\textbf{Adapter Wins} \\
\midrule

\rowcolor{TMEstripe}
4  & 40/48 & 37/48 \\

8  &
\cellcolor{TMEgreenbg}
\textcolor{TMEgreen}{\textbf{48/48}} &
31/48 \\

\rowcolor{TMEstripe}
16 & 47/48 & 37/48 \\

\bottomrule
\end{tabular}
\endgroup
\end{table}

Table~\ref{tab:tme_summary} summarizes the effectiveness of quantitative TME integration across different few-shot settings. At 16 shots, TC-LR, TC-Fusion50, TC-FusionVal, and TC-Adapter improve upon native baselines in 39/48, 47/48, 43/48, and 37/48 configurations, respectively, with mean AUROC gains of 9.32, 7.47, 8.86, and 4.32 percentage points. TC-Adapter additionally outperforms both Zero and Shuffled controls in 36/48 configurations, supporting the value of slide-specific biological signals. At 4 and 8 shots, TC-Fusion50 improves upon Native in 40/48 and 48/48 configurations, respectively, demonstrating the utility of TME measurements under limited supervision.

\subsection{Feature-Family Ablation}

To investigate the contribution of distinct biological
characteristics to TME-based classification, we group
the quantitative measurements into four feature families
per cohort. Tissue architecture (14--16 features)
captures relative areas of carcinoma, stroma, tumor
core, and invasive-margin compartments; cell composition
(28 features) describes cell-type percentages and
densities across seven cell types; and spatial
interactions (12--16 features) quantify cellular
relationships through ratios and minimum distances
at two neighborhood radii. The remaining measurements
characterize tertiary lymphoid structures (TLS;
4 features) in NSCLC, CRC, and BLCA, or tissue
geometry (8 features) in BRCA. In total, NSCLC,
CRC, and BLCA contain 62 measurements each,
while BRCA contains 64.

\begin{figure}[h]
    \centering
    \includegraphics[width=\linewidth]{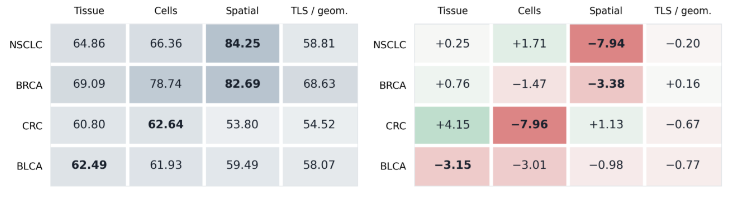}
    \caption{
    \textbf{Feature-family ablation of quantitative TME measurements}
    across four TCGA cohorts under the 16-shot setting.
    \textbf{Left:} Patient-level AUROC (\%) obtained by training
    TC-LR using each feature family independently.
    \textbf{Right:} Change in patient-level AUROC (percentage points)
    after removing each feature family and retraining TC-LR
    on the remaining measurements, relative to the full-panel
    baseline. Red indicates performance degradation upon
    removal, suggesting a positive contribution from the
    excluded family, whereas green indicates improved
    performance. Results are averaged across five
    patient-disjoint folds.
    }
    \label{fig:tme_family_ablation}
\end{figure}

We evaluate each family through two complementary
TC-LR ablations under the 16-shot setting.
\textit{Alone} trains logistic regression using
only the selected family, whereas \textit{Without}
removes that family and retrains the classifier
using the remaining measurements. Each refit
uses fold-specific preprocessing and
validation-selected regularization.
Fig.~\ref{fig:tme_family_ablation} presents the
standalone patient-level AUROC (left) and the
change relative to the full-panel model after
feature removal (right), averaged across five
patient-disjoint folds.

Spatial interactions emerge as the most informative
standalone family for NSCLC, achieving 84.25\%
AUROC compared with 78.70\% for the full panel.
Removing these features decreases AUROC by
7.94 percentage points. Similarly, spatial
interactions achieve 82.69\% AUROC independently
in BRCA, with a 3.38-point reduction upon removal.
In CRC, cell composition is most influential,
achieving the highest standalone AUROC (62.64\%)
and producing the largest performance reduction
when excluded (7.96 points). For BLCA, removing
tissue architecture and cell composition reduces
AUROC by 3.15 and 3.01 points, respectively,
indicating more distributed contributions.

Interestingly, removing certain families improves
performance, including cell composition in NSCLC
(+1.71 points) and tissue architecture in CRC
(+4.15 points). These findings suggest that some
measurements may be redundant or less informative
under limited supervision. Overall, the results
highlight substantial cohort-specific differences
in the predictive utility of biological features,
motivating selective integration of quantitative
TME context.

\subsection{Redundancy of Quantitative TME Measurements}

\begin{figure}[htbp]
    \centering
    \includegraphics[width=\linewidth]{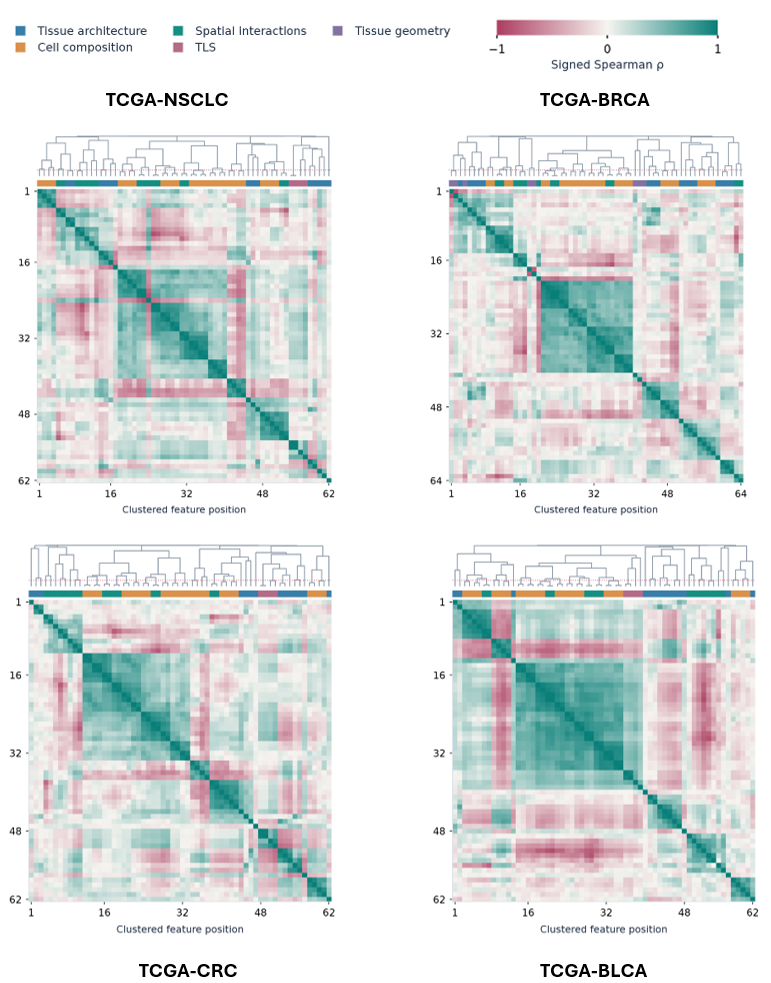}
    
\caption{\textbf{Correlation structure of quantitative TME measurements across four TCGA cohorts.}
Patient-level Spearman correlation matrices with features hierarchically clustered using complete linkage and absolute correlation distance ($1-|\rho|$). Heatmap colors represent signed correlations, while annotation bars indicate biological feature families. Distinct correlation blocks reveal structured redundancy within and across feature families, highlighting cohort-specific patterns of statistical dependence.}

    \label{fig:tme_correlation}
\end{figure}

To examine statistical dependencies among quantitative
TME measurements, we compute patient-level Spearman
correlations across the four TCGA cohorts and
hierarchically cluster features using complete
linkage and absolute correlation distance
($1-|\rho|$). Fig.~\ref{fig:tme_correlation}
visualizes the resulting correlation matrices,
with feature annotations indicating their
corresponding biological families.

The heatmaps reveal substantial but structured
redundancy across all four cohorts, characterized
by distinct blocks of positively and negatively
correlated measurements. BRCA, CRC, and BLCA
exhibit prominent clusters of strongly correlated
features, whereas NSCLC displays a more heterogeneous
correlation structure. Notably, several clusters
contain measurements from different biological
families, suggesting that distinct tissue
characteristics may capture overlapping
patient-level variation. Nevertheless, regions
of relatively weak correlation indicate that
the feature panels also retain potentially
complementary information.

These observations provide additional context
for the feature-family ablations, where excluding
certain measurements improved classification
performance. Although pairwise correlations do
not directly establish predictive redundancy,
the observed dependencies suggest that including
all biological measurements may introduce
overlapping information under limited supervision.

\subsection{Few-Shot Performance}

\begin{figure}[htbp]
    \centering
    \includegraphics[width=\linewidth]{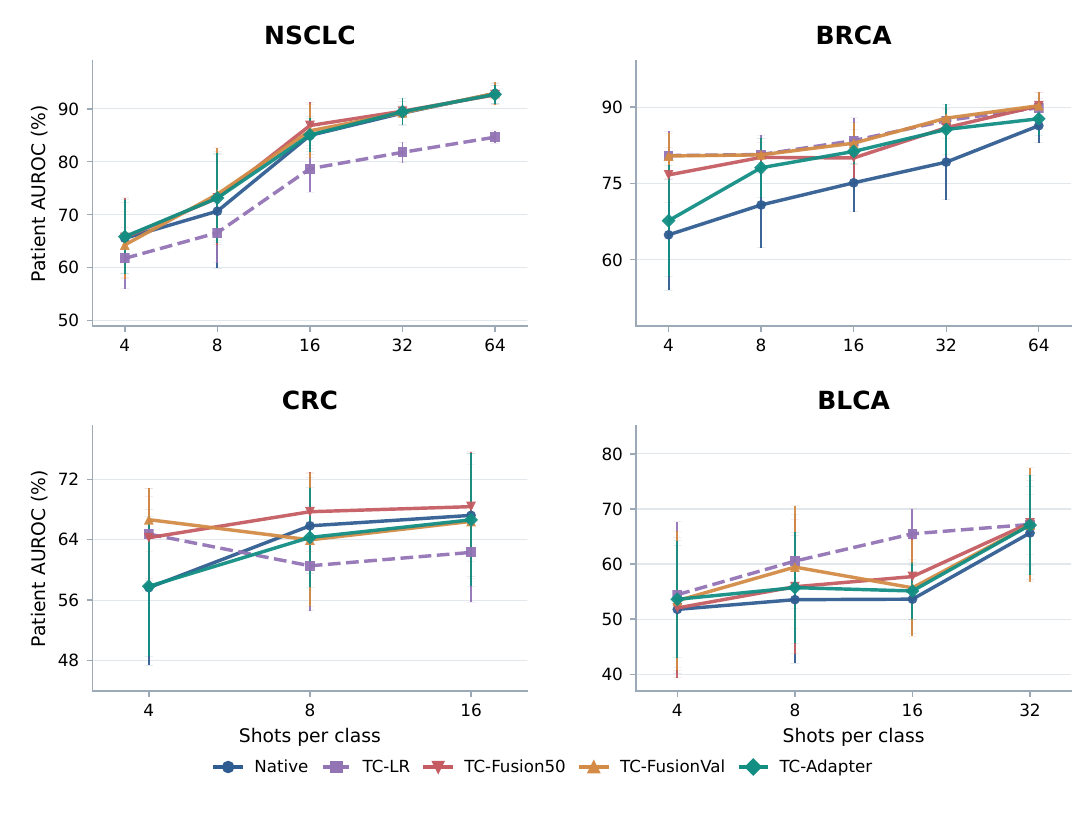}
    
\caption{\textbf{Few-shot classification performance across four TCGA cohorts.}
Patient-level AUROC (\%) of ViLa-MIL with PLIP across varying training shots per class. We compare the native WSI model, TME-only logistic regression (TC-LR), fixed-weight fusion (TC-Fusion50), validation-weighted fusion (TC-FusionVal), and TME-conditioned adaptation (TC-Adapter). Points indicate mean AUROC across five patient-disjoint folds, with error bars representing sample standard deviation. Results demonstrate cohort and shot-dependent effects of integrating quantitative TME information.}
    \label{fig:fewshot_performance}
\end{figure}

We investigate the effect of training-set size on TME-Context using ViLa-MIL with PLIP across varying shot budgets. Fig.~\ref{fig:fewshot_performance} compares the native model with TC-LR, TC-Fusion50, TC-FusionVal, and TC-Adapter. The benefits of TME integration vary across cohorts and supervision levels. 

In BRCA, TC-FusionVal substantially outperforms the native model at 4 shots (80.39\% vs. 64.89\% AUROC), while the performance gap narrows as more training samples become available. In NSCLC, fusion provides moderate gains at intermediate shot counts, but performance converges at 64 shots. CRC exhibits mixed improvements, whereas TC-LR remains particularly competitive in BLCA. Overall, these results highlight the cohort-dependent utility of quantitative TME information under limited supervision.

{
    \small
    \bibliographystyle{ieeenat_fullname}
    \bibliography{main}
}


\end{document}